\documentclass[letterpaper]{article} 
\usepackage{aaai2027}  
\usepackage[hyphens]{url}  
\usepackage{graphicx} 
\usepackage{natbib}  
\usepackage{caption} 
\usepackage{algorithm}
\usepackage{algorithmic}

\usepackage{newfloat}
\usepackage{listings}
\DeclareCaptionStyle{ruled}{labelfont=normalfont,labelsep=colon,strut=off} 
\floatstyle{ruled}
\newfloat{listing}{tb}{lst}{}
\floatname{listing}{Listing}

\usepackage{booktabs}
\usepackage{multirow}
\usepackage[table]{xcolor}
\usepackage{tabularx}
\usepackage{amsmath}
\usepackage{amsfonts}
\newcolumntype{Y}{>{\centering\arraybackslash}X}

\title{GeoRefiner: Geometry-Conditioned Plug-and-Play Action Refinement for Vision-Language-Action Models}

\author{
    Haijier Chen\textsuperscript{\rm 1},
    Shoujian Zhang\textsuperscript{\rm 1},
    Xiaoquan Sun\textsuperscript{\rm 2},
    Bo Chen\textsuperscript{\rm 2},\\
    Ziyi Ding\textsuperscript{\rm 3,\rm 4},
    Jiahui Chen\textsuperscript{\rm 2,\rm 3},
    Jiarun Zhu\textsuperscript{\rm 2},
    Huanzhang Hu\textsuperscript{\rm 5},\\
    Dongchen Zheng\textsuperscript{\rm 2,\rm 3},
    Mingqi Yuan\textsuperscript{\rm 2,\rm 3},
    Jiayu Chen\textsuperscript{\rm 2,\rm 3}\corresponding
}
\affiliations{
    \textsuperscript{\rm 1}Wuhan University, Wuhan, China\\
    \textsuperscript{\rm 2}The University of Hong Kong, Hong Kong SAR, China\\
    \textsuperscript{\rm 3}INFIFORCE, Hangzhou, China\\
    \textsuperscript{\rm 4}Tsinghua University, Beijing, China\\
    \textsuperscript{\rm 5}The Chinese University of Hong Kong, Shenzhen, China
}

\begin{document}

\maketitle

\begin{abstract}
Vision-Language-Action (VLA) models have achieved notable progress in general-purpose robotic manipulation.
However, their visual representations often lack explicit modeling and supervision of 3D spatial structure and geometric relations, which can lead to degraded performance under environmental perturbations and insufficient precision for contact-rich, fine-grained tasks.
While recent geometry-aware VLA methods incorporate geometric information into policy learning, they are often tightly coupled to backbone-specific architectures and cannot be easily adapted to different base VLAs.
To address this limitation, we introduce GeoRefiner, a geometry-conditioned plug-and-play framework for inference-time action refinement that operates downstream of the base model without modifying or retraining it.
It leverages task-relevant geometric features to predict residual action corrections and employs a staged training strategy that progressively establishes geometry-aware representations and enables lightweight adaptation to new systems. 
Extensive experiments across multiple benchmarks and diverse base VLA models demonstrate that GeoRefiner consistently improves performance, supports cross-architecture reuse, and can be adapted to new systems with limited additional training.
Code is available at: https://github.com/chenhaijier/GeoRefiner.

\end{abstract}


\section{Introduction}

Vision-Language-Action (VLA) models have emerged as a promising paradigm for general-purpose robotic manipulation by integrating visual perception, language understanding, and action generation within a unified framework~\citep{RT2,openvla,pi_0,song2026rethinking,zhu2026can}. 
Built on pretrained vision-language models (VLMs) or multimodal large language models (MLLMs)~\citep{chen2025vid}, these models inherit broad visual-semantic knowledge, enabling strong instruction-following and cross-task generalization capabilities in robotic manipulation.

\begin{figure}[t]
  \centering
  \includegraphics[width=0.95\columnwidth]{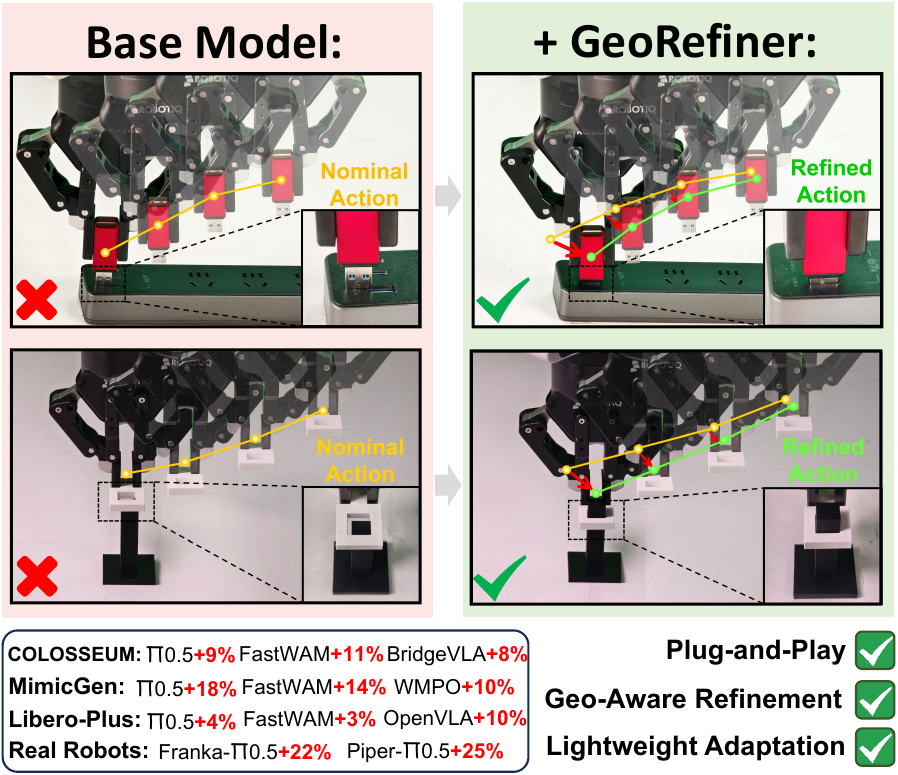}
  \caption{GeoRefiner serves as a plug-and-play downstream module that refines nominal actions from heterogeneous base VLAs without modifying or retraining them. Lightweight benchmark adapter fine-tuning supports adaptation across simulation benchmarks and robot platforms, and GeoRefiner achieves consistent gains across these settings.}
  \label{fig1}
  \end{figure}

Despite this progress, current VLA models face a fundamental limitation: their visual backbones are typically pretrained on large-scale 2D image-text data without explicit supervision of 3D spatial structure and geometric information required for robotic manipulation. 
As a result, their visual representations often rely more heavily on appearance-correlated cues than on stable and transferable geometric features. 
This limitation manifests in two main settings. 
First, changes in object appearance or size, background, and lighting can disrupt the estimation of target locations, spatial relations, and action trajectories~\citep{colosseum}. 
Second, fine-grained tasks such as grasping, insertion, assembly, and precise placement require accurate reasoning about local geometry, contact regions, and relative poses; even small errors can lead to execution failure~\citep{mimicgen}. 
These issues reduce the reliability of VLA models in complex and changing environments.

To address this limitation, recent work has incorporated specialized 3D vision models into VLA architectures~\citep{3dvla,spatialvla}. 
Existing geometry-aware VLA models typically use depth, point clouds, 3D representations, or geometry tokens to improve spatial perception, demonstrating the value of geometric information for robotic manipulation. 
However, these components are usually embedded within the VLA backbone and depend on model-specific architectures and internal feature interfaces. 
Adapting these components to a new base VLA therefore often requires redesigning the fusion mechanism, modifying the network, and performing additional training. 
This limits the reuse of geometry-aware capabilities across different VLA models, benchmarks, and robot platforms. 
A unified mechanism that can enhance multiple pretrained VLA models without modifying their internal architectures is still lacking.

We introduce GeoRefiner, a geometry-conditioned, plug-and-play action refinement framework for VLA models. 
Our key observation is that the actions produced by a base VLA often capture the correct task intent, but execution may still fail because of local errors in position, orientation, or contact under environmental perturbations or in fine-grained manipulation settings. 
Rather than modifying or retraining the base VLA, GeoRefiner is deployed as an independent module downstream of the base VLA  and applies bounded geometry-conditioned residual corrections to the nominal actions.
This design decouples geometry-aware enhancement from a specific VLA backbone and provides a reusable action refinement mechanism that can be adapted to different systems.
We evaluate GeoRefiner on COLOSSEUM, MimicGen, and LIBERO-Plus, as well as on two real-world robot platforms.
The results show consistent improvements across multiple base VLA models under environmental perturbations and on fine-grained manipulation tasks. 
Lightweight benchmark adapter fine-tuning enables cross-system adaptation by updating only 0.9M parameters.
An overview of GeoRefiner is shown in Fig.~\ref{fig1}.
Our key contributions are:
\begin{itemize}
  \item We propose GeoRefiner, a plug-and-play, geometry-aware action refinement framework that can be attached to heterogeneous base VLAs without modifying or retraining them, while supporting lightweight adaptation across benchmarks and robot platforms.
  
  \item We introduce a geometry-conditioned gated residual refinement mechanism that uses task-relevant geometric information to apply bounded corrections to nominal actions.
  
  \item We validate the effectiveness and adaptability of GeoRefiner on multiple simulation benchmarks and real-world robot platforms. We will release the code to support future research.
  
  \end{itemize}

\section{Related Work}

\subsubsection{Geometry-Aware VLA Models}



\begin{figure}[t]
  \centering
  \includegraphics[width=0.99\columnwidth]{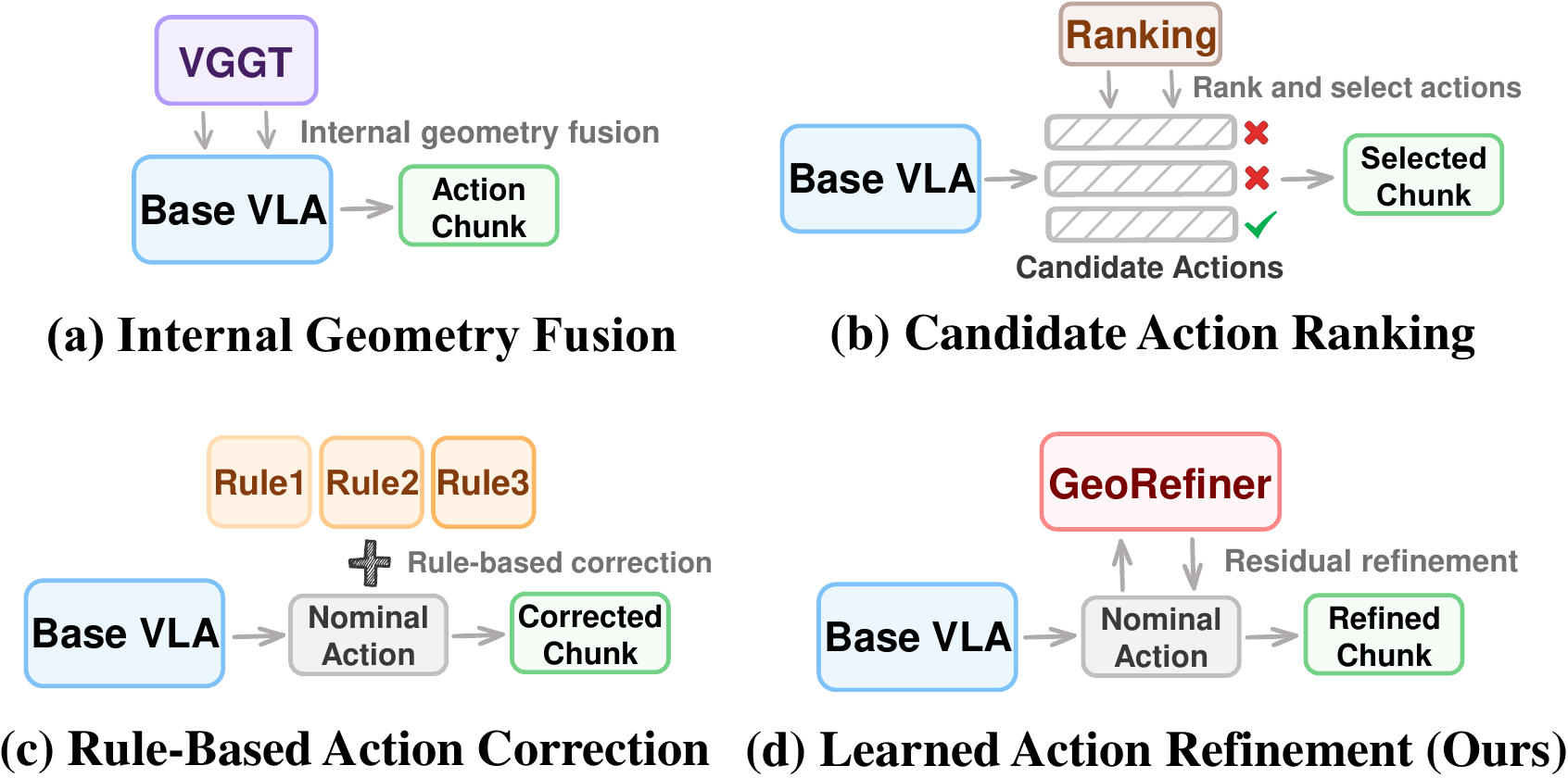}
  
  \caption{Architectural comparison of representative VLA enhancement paradigms. Unlike prior approaches based on internal geometry fusion, candidate action ranking, or rule-based action correction, GeoRefiner performs learned residual refinement downstream of the base VLA without modifying the base VLA, enabling cross-architecture reuse.}
  \label{fig2}
  \end{figure}

Recent advances in VLA modeling have introduced generalist policies such as OpenVLA~\citep{openvla}, $\pi_{0.5}$~\citep{pi_0.5}, and GR00T~\citep{gr00t}.
As physical interactions become more complex, the need to model 3D scene structure and geometric relations has motivated two broad directions in geometry-aware VLA research.
One directly incorporates depth maps, point clouds, or 3D positional representations to explicitly model scene structure and spatial relations~\citep{3dvla,spatialvla,pointvla,geovla}, while the other learns implicit geometric priors from RGB observations through auxiliary depth supervision, representation alignment, or spatial foundation models~\citep{evo0,qdepthvla,spatial,falcon}.
3D-MIX~\citep{3d-mix} systematically investigates several strategies for integrating geometric features into VLA models and uses semantically conditioned gated fusion to support different VLA architectures. 
Despite these different integration strategies, existing geometry-aware methods generally inject geometric features into the visual backbone, multimodal token stream, or action expert, as illustrated in Fig.~\ref{fig2}(a). Their geometry-aware enhancements therefore remain coupled to the internal representations and interfaces of the base VLA.
Adapting these methods to new architectures often requires modifying the model and redesigning the feature-fusion mechanism.
In contrast, GeoRefiner enables geometry-aware enhancement across different base VLAs without modifying their architectures.

\begin{figure*}[t]
  \centering
  \includegraphics[width=0.73\textwidth]{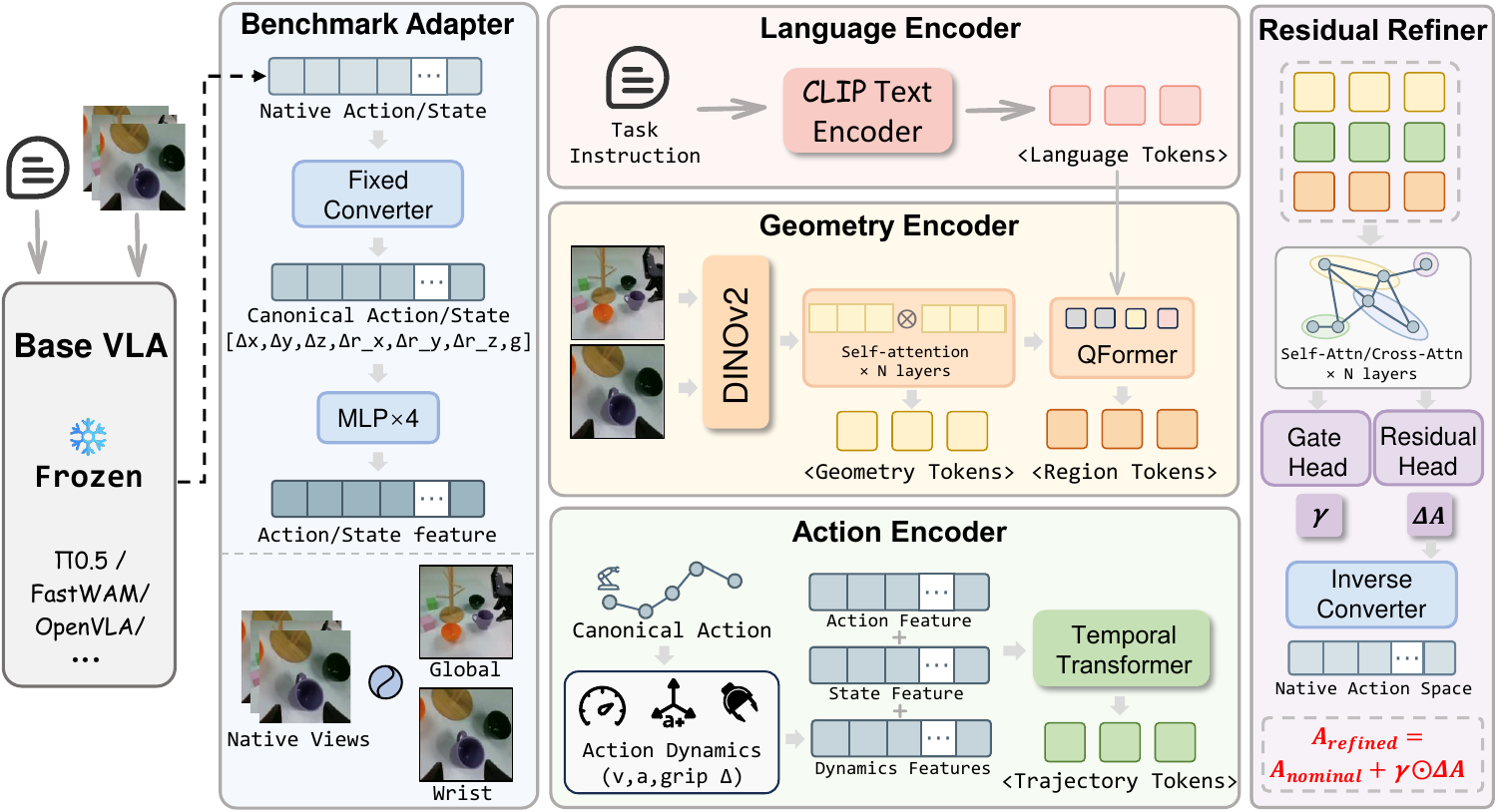}
  \caption{Architecture of GeoRefiner.
  GeoRefiner refines the nominal actions produced by a base VLA through three components. The benchmark adapter maps actions, states, and observations into a unified canonical space. The language-geometry-action encoder fuses task semantics, geometric cues, and action dynamics. The geometry-conditioned residual refiner then predicts gated and bounded residuals to correct geometry-related action errors.}
  \label{fig3}
  \end{figure*}

\subsubsection{Plug-and-Play Enhancement for VLA Models}

Recent work has explored plug-and-play enhancement from several perspectives, including observation intervention, inference-time verification, and action correction, with the goal of improving deployment performance without modifying or retraining the base VLA. 
At the action level, one representative direction samples, searches over, or verifies multiple action candidates and selects a more reliable action at test time~\citep{robomonkey,CoVer-VLA,verispace,VLA-Pilot,sun2026atomvla}, as illustrated in Fig.~\ref{fig2}(b). 
Another direction filters or modifies the actions produced by the base VLA according to predefined task stages, dynamics models, or safety constraints, as shown in Fig.~\ref{fig2}(c), thereby improving control and safety during execution~\citep{PhysVLA,vlsa,sun2606himem}.
A small number of studies have also investigated learned action correction. These methods primarily address action-chunk latency or use explicit object poses to improve sim-to-real transfer~\citep{A2C2,object}.
In contrast, GeoRefiner adopts a plug-and-play approach, directly predicting residual corrections to the nominal actions via a learned refinement module, as illustrated in Fig.~\ref{fig2}(d).



\section{Method}

We propose GeoRefiner, a geometry-conditioned plug-and-play action refinement framework for VLA models. 
GeoRefiner first uses a benchmark adapter to map heterogeneous system inputs from different benchmarks and robot platforms into a unified canonical space.
The language-geometry-action encoder then extracts task-relevant geometric representations from two-view RGB observations while jointly encoding language semantics and action trajectory dynamics. 
Based on these representations, the geometry-conditioned residual refiner predicts bounded action residuals together with refinement gates, allowing the model to selectively correct geometrically misaligned components of the nominal action. The overall architecture is shown in Fig.~\ref{fig3}.

\subsection{Benchmark Adapter}

GeoRefiner operates across heterogeneous benchmarks and robot platforms with different native action spaces, state representations, and visual observation formats.
We therefore introduce a benchmark adapter that maps heterogeneous inputs into a shared canonical space, decoupling GeoRefiner from benchmark-specific data formats.

The action and state adapters follow the same structure: a fixed converter followed by a lightweight MLP calibration module. The fixed converter applies benchmark-specific transformation rules to convert native action and state representations into end-effector-centric canonical representations. 
The canonical action at timestep $t$ is defined in the robot-base Cartesian frame as
\begin{equation}
\mathbf{a}_t =
\left[
\Delta x,
\Delta y,
\Delta z,
\Delta r_x,
\Delta r_y,
\Delta r_z,
g
\right],
\end{equation}
where the first six dimensions represent the translational and rotational motion of the end effector, and $g$ denotes the gripper command.
The MLP calibration modules then project the canonical action and state into an action feature $\mathbf{F}^{a}$ and a state feature $\mathbf{F}^{s}$, respectively. 
These learnable projections reduce distributional gaps in action and state representations across different systems.

For visual observations, the view adapter applies fixed view selection, resizing, and normalization operations to construct a two-view RGB input consisting of a global view and a wrist view. After GeoRefiner predicts the refined actions in the canonical space, an inverse action converter maps them back to the corresponding native action space for execution.

\begin{figure*}[t]
  \centering
  \includegraphics[width=0.93\textwidth]{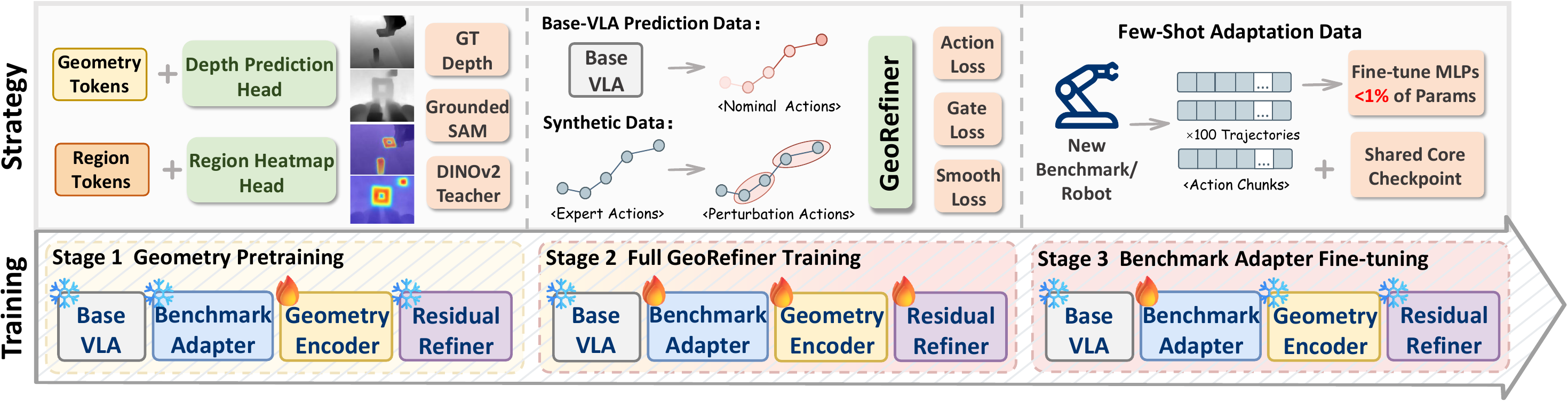}
  \caption{Overview of the three-stage training strategy. GeoRefiner is trained in three stages: geometry pretraining, full GeoRefiner training, and adapter fine-tuning. Stage 1 trains the geometry encoder with depth and region supervision. Stage 2 trains the complete GeoRefiner using synthetic perturbation data and base-VLA prediction data. Stage 3 freezes the GeoRefiner core and fine-tunes only the benchmark adapter for a new benchmark or robot platform.}
  \label{fig4}
  \end{figure*}

\subsection{Language-Geometry-Action Encoder}

The language-geometry-action encoder jointly represents task semantics, visual geometry, and action trajectory dynamics, providing the contextual information required for action refinement. 
For task semantics, we use a lightweight CLIP text encoder~\citep{clip} to encode the task instruction into language tokens $\mathbf{F}^{l}$.

\subsubsection{Geometry Encoder}

We use DINOv2~\citep{dinov2} as the visual encoder to extract global-view tokens $\mathbf{X}^{g}$ and wrist-view tokens $\mathbf{X}^{w}$ from the global and wrist observations $\mathbf{I}^{g}$ and $\mathbf{I}^{w}$, respectively. The two token sequences are concatenated and processed by a self-attention transformer to model geometric relations across views, producing geometry tokens $\mathbf{G}$.

In addition to modeling cross-view geometry, effective action refinement benefits from localizing task-relevant regions, such as target objects and manipulable object parts. We therefore employ a QFormer~\citep{qformer} with learnable region queries. Conditioned on the geometry tokens $\mathbf{G}$ and language tokens $\mathbf{F}^{l}$, the region queries interact with visual geometry and task semantics through cross-attention, yielding language-guided region tokens $\mathbf{R}$.

\subsubsection{Action Encoder}

Given the nominal action chunk $\mathbf{A}_{\mathrm{nominal}}$, we construct action dynamics features containing the current action, gripper velocity and acceleration, and gripper transition. These features describe motion patterns and phase transitions within the nominal trajectory. The action dynamics features are fused with the action feature $\mathbf{F}^{a}$ and state feature $\mathbf{F}^{s}$ produced by the benchmark adapter. A lightweight temporal transformer encoder then processes the fused sequence to obtain trajectory tokens $\mathbf{T}$.

\subsection{Geometry-Conditioned Residual Refiner}

The geometry-conditioned residual refiner applies conservative corrections to the nominal action using visual geometry and temporal action information. We concatenate the geometry tokens $\mathbf{G}$ and language-guided region tokens $\mathbf{R}$ to form the geometry context $\mathbf{C}$. The trajectory tokens $\mathbf{T}$ serve as queries and interact with $\mathbf{C}$ through stacked self-attention and cross-attention blocks, producing the fused action representation $\mathbf{F}$.

To avoid unnecessary corrections, the gate head is applied token-wise to $\mathbf{F}$ and outputs one refinement gate for each timestep and action dimension:
\begin{equation}
\boldsymbol{\gamma}
=
\operatorname{sigmoid}
\left(
\operatorname{MLP}_{\mathrm{gate}}
\left(
\operatorname{LayerNorm}(\mathbf{F})
\right)
\right).
\end{equation}
A temporal residual block models local dependencies in $\mathbf{F}$ to obtain $\mathbf{H}$, from which the bounded residual is predicted:
\begin{equation}
\Delta \mathbf{A}
=
s \cdot
\tanh
\left(
\operatorname{MLP}_{\mathrm{res}}
\left(
\operatorname{LayerNorm}(\mathbf{H})
\right)
\right),
\end{equation}
where $s$ controls the maximum residual magnitude. The refined action is then computed as
\begin{equation}
\mathbf{A}_{\mathrm{refined}}
=
\mathbf{A}_{\mathrm{nominal}}
+
\boldsymbol{\gamma}
\odot
\Delta \mathbf{A},
\end{equation}
where $\odot$ denotes element-wise multiplication. This gated residual formulation preserves the nominal trajectory while selectively controlling the magnitude of each correction.

\subsection{Three-Stage Training}

GeoRefiner is trained in three stages to progressively learn geometry-aware representations, develop residual-refinement capabilities, and enable cross-system adaptation.
Stage 1 performs geometry pretraining, enabling the geometry encoder to extract scene structure and task-relevant regions from RGB observations.
Stage 2 trains the complete GeoRefiner to perform geometry-conditioned residual correction. 
Stage 3 adapts the model to a new benchmark or robot platform by fine-tuning only a small number of benchmark adapter parameters.
The training procedure is illustrated in Fig.~\ref{fig4}.

\begin{table*}[t]
  \centering
  {\small
  \setlength{\tabcolsep}{1.8pt}
  \renewcommand{\arraystretch}{0.95}
  \def\tabonehead#1{{\fontsize{9pt}{8.5pt}\selectfont #1}}
  \begin{tabularx}{\textwidth}{l>{\centering\arraybackslash}p{0.062\textwidth}>{\centering\arraybackslash}p{0.047\textwidth}>{\centering\arraybackslash}p{0.076\textwidth}>{\centering\arraybackslash}p{0.07\textwidth}Y>{\centering\arraybackslash}p{0.074\textwidth}>{\centering\arraybackslash}p{0.061\textwidth}YYYY}
  \toprule
  Model & Avg. & \tabonehead{Clean} & \tabonehead{MO-Color} & \tabonehead{MO-Size} & \tabonehead{MO-Texture} & \tabonehead{RO-Color} & \tabonehead{RO-Size} & \tabonehead{RO-Texture} & \tabonehead{Light-Color} & \tabonehead{Table-Color} & \tabonehead{Distractor} \\
  \midrule
  $\pi_{0.5}$ & 55.6 & 66.3 & 43.8 & 64.7 & 47.6 & 56.9 & 45.3 & 61.8 & 53.1 & 70.4 & 46.1 \\
  \rowcolor{gray!15}
  +GeoRefiner & 64.3 & 72.0 & 57.4 & 72.1 & 55.7 & 64.4 & 58.2 & 70.6 & 60.3 & 76.4 & 55.9 \\
  \midrule
  FastWAM & 50.3 & 65.9 & 38.6 & 58.4 & 43.2 & 52.7 & 39.5 & 55.8 & 46.1 & 61.3 & 41.5 \\
  \rowcolor{gray!15}
  +GeoRefiner & 61.5 & 73.8 & 54.8 & 67.8 & 53.9 & 64.3 & 54.9 & 65.9 & 55.9 & 69.8 & 53.9 \\
  \midrule
  BridgeVLA & 65.8 & 73.1 & 60.5 & 69.3 & 63.5 & 63.8 & 61.7 & 68.4 & 69.7 & 75.7 & 51.8 \\
  \rowcolor{gray!15}
  +GeoRefiner & 73.3 & 77.9 & 72.2 & 75.5 & 70.5 & 69.7 & 72.6 & 75.5 & 76.1 & 80.9 & 62.1 \\
  \bottomrule
  \end{tabularx}}
  \caption{Results on the COLOSSEUM benchmark.
  We report success rates (\%) under the clean setting and nine environmental perturbations. GeoRefiner reduces performance degradation across diverse environmental perturbations for multiple base VLAs.}
  \label{tab1}
  \end{table*}
  
  \begin{table*}[t]
  \centering
  \begin{minipage}[t]{0.44\textwidth}
  \vspace{0pt}
  \centering
  {\small
  \setlength{\tabcolsep}{1.2pt}
  \renewcommand{\arraystretch}{0.95}
  \begin{tabularx}{\linewidth}{l>{\centering\arraybackslash}p{0.20\linewidth}YYYY}
  \toprule
  Model & Avg. & Coffee & ST & TPA & Square \\
  \midrule
  $\pi_{0.5}$ & 36.3 & 45.5 & 51.1 & 20.4 & 28.2 \\
  \rowcolor{gray!15}
  +GeoRefiner & 54.5(+18.2) & 60.2 & 68.0 & 43.0 & 46.8 \\
  \midrule
  FastWAM & 41.5 & 55.8 & 49.2 & 28.7 & 32.3 \\
  \rowcolor{gray!15}
  +GeoRefiner & 55.0(+13.5) & 66.0 & 62.0 & 46.3 & 45.7 \\
  \midrule
  WMPO & 47.1 & 61.7 & 56.3 & 37.5 & 32.8 \\
  \rowcolor{gray!15}
  +GeoRefiner & 56.7(+9.6) & 68.8 & 64.9 & 50.2 & 42.9 \\
  \bottomrule
  \end{tabularx}}  
  \caption{Results on the MimicGen benchmark. 
  We report success rates (\%) on four contact-sensitive, fine-grained tasks. ST and TPA denote Stack Three and Three-Piece Assembly. GeoRefiner achieves an average gain of 13.8 percentage points across three base VLAs.}
  \label{tab2}
  \end{minipage}
  \hfill
  \begin{minipage}[t]{0.55\textwidth}
  \vspace{0pt}
  \centering
  \def\liberotablescale{0.95}
  {\small
  \setlength{\tabcolsep}{0.8pt}
  \renewcommand{\arraystretch}{\liberotablescale}
  \begin{tabularx}{\linewidth}{l>{\centering\arraybackslash}p{0.15\linewidth}YYYYYYY}
  \toprule
  Model & Avg. & Cam. & Init & Lang. & Light & BG. & Noise & Layout \\
  \midrule
  $\pi_{0.5}$ & 82.6 & 70.6 & 78.2 & 77.4 & 92.4 & 91.1 & 84.5 & 83.8 \\
  \rowcolor{gray!15}
  +GeoRefiner & 86.4(+3.8) & 77.4 & 83.1 & 82.7 & 93.6 & 92.5 & 88.0 & 87.5 \\
  \midrule
  FastWAM & 84.7 & 72.9 & 79.8 & 80.2 & 93.8 & 93.2 & 86.4 & 86.3 \\
  \rowcolor{gray!15}
  +GeoRefiner & 87.8(+3.1) & 78.5 & 84.1 & 84.7 & 94.6 & 94.1 & 89.2 & 89.4 \\
  \midrule
  OpenVLA-OFT & 69.7 & 58.2 & 30.6 & 75.5 & 89.2 & 91.1 & 71.7 & 71.9 \\
  \rowcolor{gray!15}
  +GeoRefiner & 79.8(+10.1) & 74.0 & 59.9 & 86.8 & 90.2 & 91.5 & 78.2 & 78.0 \\
  \bottomrule
  \end{tabularx}}
  \caption{Results on the LIBERO-Plus benchmark.
  We report success rates (\%) across seven evaluation variations. With a single 0.9M benchmark adapter fine-tuned on 100 trajectories, GeoRefiner improves all three base VLAs, including OpenVLA-OFT, which is held out from all stages of GeoRefiner training.}
  \label{tab3}
  \end{minipage}
  \end{table*}

\subsubsection{Geometry Pretraining}

In stage 1, we train the geometry encoder while freezing the remaining components of GeoRefiner. To provide explicit geometric supervision, we introduce two temporary auxiliary heads: a depth prediction head and a region heatmap head. The depth prediction head uses a DPT-style decoder~\citep{dpt} to decode the geometry tokens $\mathbf{G}$ into a dense depth map. The region heatmap head uses the region tokens $\mathbf{R}$ to attend to $\mathbf{G}$ and converts the resulting attention maps into task-relevant region predictions.

The stage 1 loss is defined as:
\begin{equation}
\mathcal{L}_{\mathrm{stage1}}
=
\mathcal{L}_{\mathrm{depth}}
+
\mathcal{L}_{\mathrm{region}}
+
\mathcal{L}_{\mathrm{dino}}.
\end{equation}

Here, $\mathcal{L}_{\mathrm{depth}}$ is a Smooth L1 loss between the predicted and ground-truth depth maps. $\mathcal{L}_{\mathrm{region}}$ combines binary cross-entropy and Dice losses to supervise the task-relevant region heatmaps, using pseudo-labels generated by Grounded-SAM~\citep{groundedsam}. $\mathcal{L}_{\mathrm{dino}}$ is a cosine loss that aligns the learned visual features with those produced by a frozen DINOv2 teacher encoder, preventing the pretrained visual representations from degrading under geometric supervision.

\subsubsection{Full GeoRefiner Training}

In stage 2, we jointly train the complete GeoRefiner, including the benchmark adapter, language-geometry-action encoder, and geometry-conditioned residual refiner.
Stage 2 trains GeoRefiner to correct errors in nominal actions using expert actions as supervision.
We therefore construct nominal actions from two sources. 
The first source is synthetic perturbation data, generated by adding random errors to expert actions to construct nominal actions. 
The second is base-VLA prediction data, in which the nominal actions are obtained from the actual predictions of base VLA models.





The stage 2 loss is defined as:
\begin{equation}
\mathcal{L}_{\mathrm{stage2}}
=
\mathcal{L}_{\mathrm{action}}
+
\lambda_{\mathrm{gate}}\mathcal{L}_{\mathrm{gate}}
+
\lambda_{\mathrm{smooth}}\mathcal{L}_{\mathrm{smooth}}.
\end{equation}
Here, $\mathcal{L}_{\mathrm{action}}$ is a dimension-weighted Smooth L1 loss between the refined and expert actions, computed over the position, rotation, and gripper components. 
$\mathcal{L}_{\mathrm{gate}}$ is a mean $\ell_1$ penalty on the refinement gate $\boldsymbol{\gamma}$ to discourage unnecessary corrections, while $\mathcal{L}_{\mathrm{smooth}}$ penalizes the $\ell_2$ norm of the difference between residuals at adjacent timesteps to encourage temporal smoothness.
$\lambda_{\mathrm{gate}}$ and $\lambda_{\mathrm{smooth}}$ denote the weights of the gate regularization and temporal smoothness terms, respectively.

\subsubsection{Adapter Fine-tuning}

In stage 3, the GeoRefiner core is frozen, and only the MLP layers in the benchmark adapter are fine-tuned. 
These layers align the native action and state representations of a new system with GeoRefiner’s canonical feature space, accounting for differences in action scales, state distributions, and feature distributions across benchmarks and robot platforms.
Stage 3 uses only the stage 2 action loss $\mathcal{L}_{\mathrm{action}}$.

\begin{figure*}[t]
  \centering
  \includegraphics[width=0.95\textwidth]{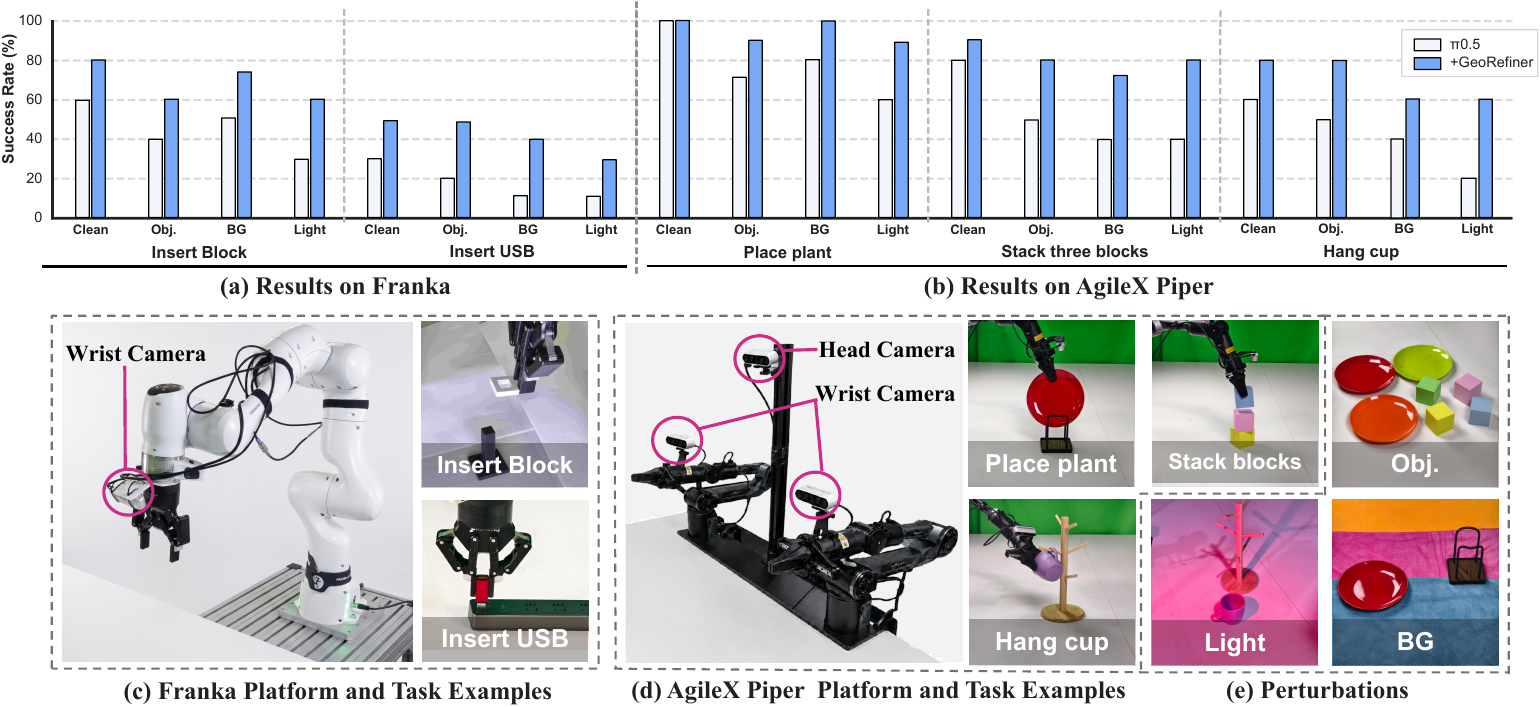}
  \caption{Real-world evaluation on Franka and AgileX Piper.
  We evaluate GeoRefiner on five real-world tasks across the two robot platforms. (a)–(b) report success rates under clean and perturbed conditions. (c)–(d) show the platforms and task examples, and (e) illustrates the evaluated perturbations.}
  \label{fig5}
  \end{figure*}

\section{Experiments}

\subsection{Experimental Setup}

\subsubsection{Training Details}

GeoRefiner is trained in three stages. 
In stage 1, we pretrain the geometry encoder on 120k two-view RGB observations, including 90k simulated samples and 30k samples collected on the Piper and Franka platforms. Simulator-provided depth supervises the simulation data, while pseudo-depth generated by Depth Anything~\citep{depthanything} supervises the real-world data; Grounded-SAM generates task-relevant region heatmaps for both data sources.
In stage 2, synthetic perturbation data are constructed by adding action errors to 4,400 expert trajectories collected from COLOSSEUM~\citep{colosseum}, MimicGen~\citep{mimicgen}, Piper, and Franka. We also collect base-VLA predictions from $\pi_{0.5}$~\citep{pi_0.5}, FastWAM~\citep{fastwam}, WMPO~\citep{wmpo}, and BridgeVLA~\citep{bridgevla} across the same benchmarks and platforms. The adapter for each benchmark or robot platform is jointly trained with the shared GeoRefiner core.
In stage 3, GeoRefiner is adapted to LIBERO-Plus~\citep{liberoplus}, which is excluded from stage 2. We freeze the core and fine-tune the corresponding adapter for 2k steps using synthetic perturbation data constructed from 100 LIBERO-Plus trajectories. Only 0.9M of GeoRefiner's approximately 400M parameters are trainable in this stage. Each benchmark or robot platform uses a separate set of benchmark adapter parameters for its action, state, and observation formats, shared by all base VLAs within that system. The adapters for COLOSSEUM, MimicGen, Piper, and Franka are trained during stage 2, while the LIBERO-Plus adapter is trained in stage 3.


\subsubsection{Benchmarks and Platforms}

We evaluate GeoRefiner on three simulation benchmarks: COLOSSEUM, MimicGen, and LIBERO-Plus. 
COLOSSEUM assesses action refinement under variations in object properties, background, texture, and lighting. 
MimicGen includes contact-sensitive, fine-grained manipulation tasks to evaluate action refinement in grasping, assembly, and placement. 
LIBERO-Plus is excluded from stage 2 training and is used to evaluate whether GeoRefiner can adapt to a new benchmark through lightweight adapter fine-tuning.

We also conduct real-world experiments on five tasks across the Franka and AgileX Piper robot platforms, as shown in Fig.~\ref{fig5}(c)--(d). 
Each task is evaluated under four conditions, illustrated in Fig.~\ref{fig5}(e): clean, object perturbation (Obj.), background perturbation (BG), and lighting perturbation.
Object perturbation changes the properties or placement of the target objects, background perturbation modifies the appearance of the workspace background, and lighting perturbation changes the scene illumination.

\subsubsection{Baselines and Evaluation Protocol}


For the simulation experiments, we evaluate GeoRefiner with five base action models: $\pi_{0.5}$, FastWAM, WMPO, BridgeVLA, and OpenVLA-OFT~\citep{openvlaoft}.
WMPO and BridgeVLA are leading methods on MimicGen and COLOSSEUM, respectively.
While $\pi_{0.5}$ represents a conventional VLA, FastWAM follows the world-action-model (WAM) paradigm, allowing us to evaluate GeoRefiner on embodied action models beyond standard VLAs.
No data generated by OpenVLA-OFT are used to train GeoRefiner, allowing us to evaluate adaptation to an unseen base VLA.
For all real-world experiments, we use $\pi_{0.5}$ as the base VLA.
For COLOSSEUM, MimicGen, and LIBERO-Plus, we follow the task configurations, fine-tuning settings, and evaluation protocols used by BridgeVLA, WMPO, and OpenVLA-OFT, respectively.
All base VLAs compared within each benchmark are trained using the same data and settings.
For each real-world task, $\pi_{0.5}$ is fine-tuned using 200 demonstration trajectories.
We conduct 50 independent trials for each task under each evaluation condition and report the success rate.
In all experiments, GeoRefiner takes only global and wrist RGB observations, robot state, task instruction, and the base VLA’s nominal action as input.

\begin{figure*}[t]
  \centering
  \includegraphics[width=0.95\textwidth]{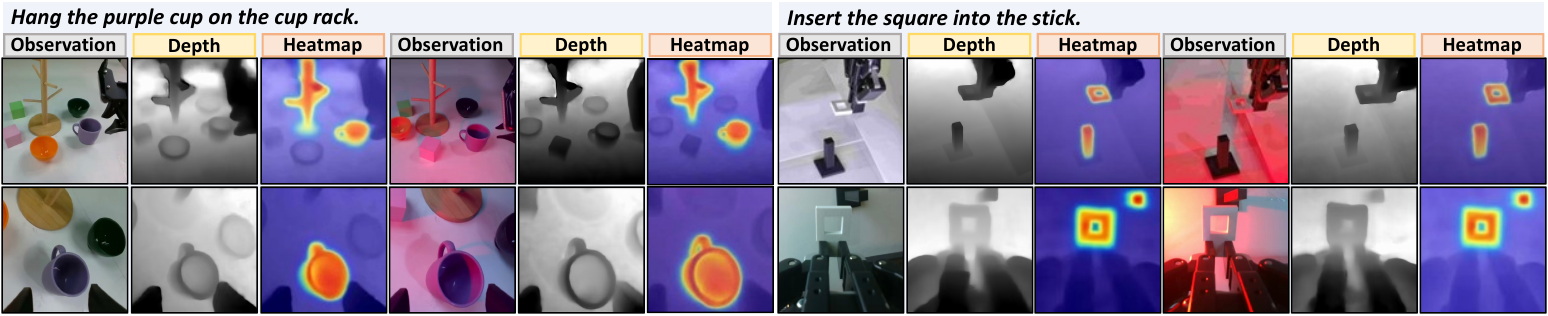}
  \caption{Geometry visualization under real-world perturbations.
  We use the depth prediction head and region heatmap head employed during stage 1 to visualize the geometric representations of real-world observations. 
  The figure shows two real-world tasks under clean conditions and lighting perturbations.}
  \label{fig6}
\end{figure*}

\subsection{Simulation Results}

GeoRefiner consistently improves all evaluated base VLAs across the three simulation benchmarks.
As shown in Tab.~\ref{tab1}, environmental perturbations generally reduce base-VLA performance relative to the clean setting. GeoRefiner mitigates this degradation across models by using task-relevant geometry to refine nominal actions.
As shown in Tab.~\ref{tab2}, GeoRefiner yields an average improvement of 13.8 percentage points across the three base VLAs on MimicGen. 
These tasks require precise control over end-effector position and orientation, as well as contact interactions, because small terminal errors can cause failure.
By identifying task-relevant manipulation regions and locally refining the nominal actions, GeoRefiner reduces end-effector alignment errors in fine-grained manipulation.
As shown in Tab.~\ref{tab3}, GeoRefiner improves all three base VLAs on LIBERO-Plus by fine-tuning a single benchmark adapter using 100 trajectories.
In particular, it achieves a 10.1 percentage-point gain on OpenVLA-OFT, although no OpenVLA-OFT-generated data were used in any stage of GeoRefiner training.
These results show that GeoRefiner supports cross-architecture reuse and can be adapted to new benchmarks with limited data and parameter updates.

\begin{table}[t]
  \centering
  {\fontsize{9pt}{9.5pt}\selectfont
  \setlength{\tabcolsep}{1.2pt}
  \renewcommand{\arraystretch}{0.95}
  \begin{tabularx}{\columnwidth}{>{\raggedright\arraybackslash}p{0.42\columnwidth}YYYY>{\centering\arraybackslash}p{0.04\columnwidth}Y}
  \toprule
   & Cam. & Init & Lang. & Light & $\cdots$ & Avg. \\
  \midrule
  \rowcolor{gray!15}
  \multicolumn{7}{l}{\textbf{\textit{Training Strategy}}} \\
  w/o Stage 3 & +5.9 & +14.6 & +3.8 & +0.0 & $\cdots$ & +4.3 \\
  Stage 3 w/ 50 Traj. & +11.2 & +27.7 & +9.4 & +0.5 & $\cdots$ & +8.7 \\
  Stage 3 w/ 100 Traj. (Ours) & +15.8 & +29.3 & +11.3 & +1.0 & $\cdots$ & +10.1 \\
  Stage 3 w/ 200 Traj. & +16.4 & +29.1 & +12.8 & +1.0 & $\cdots$ & +10.3 \\
  Stage 2 w/ OpenVLA-OFT & \textbf{+17.9} & \textbf{+29.6} & \textbf{+13.2} & \textbf{+1.7} & $\cdots$ & \textbf{+12.7} \\
  \midrule
  \rowcolor{gray!15}
  \multicolumn{7}{l}{\textbf{\textit{Architecture}}} \\
  w/o Refinement Gate & +13.2 & +26.3 & +7.6 & -2.3 & $\cdots$ & +7.9 \\
  w/o Region Tokens & +4.9 & +18.4 & +5.9 & +0.0 & $\cdots$ & +3.2 \\
  Full GeoRefiner (Ours) & \textbf{+15.8} & \textbf{+29.3} & \textbf{+11.3} & \textbf{+1.0} & $\cdots$ & \textbf{+10.1} \\
  \bottomrule
  \end{tabularx}}
  \caption{Ablation studies on LIBERO-Plus.
  Using OpenVLA-OFT as the base VLA, we report GeoRefiner's absolute success-rate gains in percentage points.}
  \label{tab4}
\end{table}

\subsection{Real-World Results}

As shown in Fig.~\ref{fig5}(a)--(b), GeoRefiner improves the success rates of $\pi_{0.5}$ across all tasks and evaluation conditions on both Franka and AgileX Piper. 
The gains are particularly pronounced for the fine-grained insertion tasks on Franka, where GeoRefiner corrects small positional and orientational errors in the nominal actions that would otherwise prevent successful execution. 
Under object, background, and lighting perturbations, GeoRefiner restores performance to approximately the clean level of the base VLA and exceeds it in several settings, suggesting that its geometry-aware representations make action predictions more robust to environmental changes.

To further examine the learned geometric representations, we apply the depth prediction head and region heatmap head from stage 1 to produce depth and region visualizations for real-world task observations. 
As shown in Fig.~\ref{fig6}, the predicted depth structure remains stable under substantial lighting changes, while GeoRefiner continues to attend to task-relevant objects and manipulation regions. 
This shows that the learned representations are less sensitive to appearance variations while preserving useful geometric context for action refinement under perturbations. 
The consistent improvements on both robot platforms further demonstrate the applicability of GeoRefiner to different robot embodiments.

\subsection{Ablation Studies}


We conduct ablations on LIBERO-Plus using OpenVLA-OFT as the base VLA (Tab.~\ref{tab4}).
The \textit{w/o Stage 3} setting uses no LIBERO-Plus data for additional adaptation but still achieves an average gain of 4.3 percentage points, indicating that the shared GeoRefiner core retains some zero-shot transfer capability.  
In the \textit{Stage 3 w/ 50/100/200 Traj.} settings, we fine-tune the benchmark adapter on the corresponding number of trajectories.
Performance improves with more data but begins to saturate beyond 100 trajectories, suggesting a reasonable balance between adaptation cost and performance.
In the \textit{Stage 2 w/ OpenVLA-OFT} setting, LIBERO-Plus data generated by OpenVLA-OFT are added to the stage 2 training data to jointly train the complete GeoRefiner. 
This setting achieves the best overall performance, showing that direct exposure to the visual distribution of the target setting and the base VLA's action error patterns further improves refinement performance.
We also remove two key model components. 
Removing the refinement gate reduces the average gain and leads to a performance drop under lighting perturbations, suggesting that the model may over-correct otherwise reliable nominal actions without explicit control over correction magnitude.
Removing the region tokens also reduces the average gain, indicating that global geometry tokens alone are insufficient for precisely identifying target objects, contact regions, and manipulation boundaries.

\section{Conclusion}

We presented GeoRefiner, a geometry-conditioned plug-and-play action refinement framework for VLA models. 
Given the nominal actions produced by a base VLA, GeoRefiner uses a benchmark adapter to align heterogeneous system inputs and combines geometric information, task semantics, and action trajectory dynamics to predict gated and bounded residual corrections. 
This design preserves the original action intent while correcting local errors in position, orientation, and contact, without modifying or retraining the base VLA.
Through a three-stage training strategy, GeoRefiner progressively learns geometry-aware representations and develops residual-refinement capabilities while enabling lightweight cross-system adaptation. 
Experiments across multiple benchmarks, base VLA models, and real-world robot platforms demonstrate its effectiveness and adaptability, while the ablation studies quantify the effects of the key model components and training stages.
Despite these results, GeoRefiner is designed for local action refinement and assumes that the base VLA produces nominal actions consistent with the intended task; high-level semantic or planning errors therefore remain beyond its current scope.

\section*{Acknowledgments}

This work was supported in part by the National Natural Science Foundation of China under Grant No. 62603568 and the HK UGC Early Career Scheme under Grant No. HKU 27205826. We also thank INFIFORCE for providing computing resources.

\bibliography{aaai2027}

@article{chen2025vid,
  title={Vid-LLM: A Compact Video-based 3D Multimodal LLM with Reconstruction-Reasoning Synergy},
  author={Chen, Haijier and Xu, Bo and Zhang, Shoujian and Liu, Haoze and Lin, Jiaxuan and Wang, Jingrong},
  journal={arXiv preprint arXiv:2509.24385},
  year={2025}
}

@article{RT2,
  title={Rt-2: Vision-language-action models transfer web knowledge to robotic control, 2023},
  author={Brohan, Anthony and Brown, Noah and Carbajal, Justice and Chebotar, Yevgen and Chen, Xi and Choromanski, Krzysztof and Ding, Tianli and Driess, Danny and Dubey, Avinava and Finn, Chelsea and others},
  journal={URL https://arxiv. org/abs/2307.15818},
  volume={1},
  pages={2},
  year={2024}
}

@article{openvla,
  title={Openvla: An open-source vision-language-action model},
  author={Kim, Moo Jin and Pertsch, Karl and Karamcheti, Siddharth and Xiao, Ted and Balakrishna, Ashwin and Nair, Suraj and Rafailov, Rafael and Foster, Ethan and Lam, Grace and Sanketi, Pannag and others},
  journal={arXiv preprint arXiv:2406.09246},
  year={2024}
}

@article{pi_0,
  title={{$\pi_0$}: A Vision-Language-Action Flow Model for General Robot Control},
  author={Black, Kevin and Brown, Noah and Driess, Danny and Esmail, Adnan and Equi, Michael and Finn, Chelsea and Fusai, Niccolo and Groom, Lachy and Hausman, Karol and Ichter, Brian and others},
  journal={arXiv preprint arXiv:2410.24164},
  year={2024}
}

@article{pi_0.5,
  title={{$\pi_{0.5}$}: A Vision-Language-Action Model with Open-World Generalization},
  author={Intelligence, Physical and Black, Kevin and Brown, Noah and Darpinian, James and Dhabalia, Karan and Driess, Danny and Esmail, Adnan and Equi, Michael and Finn, Chelsea and Fusai, Niccolo and others},
  journal={arXiv preprint arXiv:2504.16054},
  year={2025}
}

@article{colosseum,
  title={The colosseum: A benchmark for evaluating generalization for robotic manipulation},
  author={Pumacay, Wilbert and Singh, Ishika and Duan, Jiafei and Krishna, Ranjay and Thomason, Jesse and Fox, Dieter},
  journal={arXiv preprint arXiv:2402.08191},
  year={2024}
}

@article{liberoplus,
  title={Libero-plus: In-depth robustness analysis of vision-language-action models},
  author={Fei, Senyu and Wang, Siyin and Shi, Junhao and Dai, Zihao and Cai, Jikun and Qian, Pengfang and Ji, Li and He, Xinzhe and Zhang, Shiduo and Fei, Zhaoye and others},
  journal={arXiv preprint arXiv:2510.13626},
  year={2025}
}

@article{mimicgen,
  title={Mimicgen: A data generation system for scalable robot learning using human demonstrations},
  author={Mandlekar, Ajay and Nasiriany, Soroush and Wen, Bowen and Akinola, Iretiayo and Narang, Yashraj and Fan, Linxi and Zhu, Yuke and Fox, Dieter},
  journal={arXiv preprint arXiv:2310.17596},
  year={2023}
}

@article{gr00t,
  title={Gr00t n1: An open foundation model for generalist humanoid robots},
  author={Bjorck, Johan and Casta{\~n}eda, Fernando and Cherniadev, Nikita and Da, Xingye and Ding, Runyu and Fan, Linxi and Fang, Yu and Fox, Dieter and Hu, Fengyuan and Huang, Spencer and others},
  journal={arXiv preprint arXiv:2503.14734},
  year={2025}
}

@article{3dvla,
  title={3d-vla: A 3d vision-language-action generative world model},
  author={Zhen, Haoyu and Qiu, Xiaowen and Chen, Peihao and Yang, Jincheng and Yan, Xin and Du, Yilun and Hong, Yining and Gan, Chuang},
  journal={arXiv preprint arXiv:2403.09631},
  year={2024}
}

@article{spatialvla,
  title={Spatialvla: Exploring spatial representations for visual-language-action model},
  author={Qu, Delin and Song, Haoming and Chen, Qizhi and Yao, Yuanqi and Ye, Xinyi and Ding, Yan and Wang, Zhigang and Gu, JiaYuan and Zhao, Bin and Wang, Dong and others},
  journal={arXiv preprint arXiv:2501.15830},
  year={2025}
}

@article{pointvla,
  title={Pointvla: Injecting the 3d world into vision-language-action models},
  author={Li, Chengmeng and Wen, Junjie and Peng, Yaxin and Peng, Yan and Zhu, Yichen},
  journal={IEEE Robotics and Automation Letters},
  volume={11},
  number={3},
  pages={2506--2513},
  year={2026},
  publisher={IEEE}
}

@article{geovla,
  title={Geovla: Empowering 3d representations in vision-language-action models},
  author={Sun, Lin and Xie, Bin and Liu, Yingfei and Shi, Hao and Wang, Tiancai and Cao, Jiale},
  journal={arXiv preprint arXiv:2508.09071},
  year={2025}
}

@article{evo0,
  title={Evo-0: Vision-language-action model with implicit spatial understanding},
  author={Lin, Tao and Li, Gen and Zhong, Yilei and Zou, Yanwen and Du, Yuxin and Liu, Jiting and Gu, Encheng and Zhao, Bo},
  journal={arXiv preprint arXiv:2507.00416},
  year={2025}
}

@article{qdepthvla,
  title={QDepth-VLA: quantized depth prediction as auxiliary supervision for vision-language-action models},
  author={Li, Yixuan and Chen, Yuhui and Zhou, Mingcai and Li, Haoran and Zhang, Zhengtao and Zhao, Dongbin},
  journal={arXiv preprint arXiv:2510.14836},
  year={2025}
}

@article{spatial,
  title={Spatial forcing: Implicit spatial representation alignment for vision-language-action model},
  author={Li, Fuhao and Song, Wenxuan and Zhao, Han and Wang, Jingbo and Ding, Pengxiang and Wang, Donglin and Zeng, Long and Li, Haoang},
  journal={arXiv preprint arXiv:2510.12276},
  year={2025}
}

@article{falcon,
  title={From spatial to actions: Grounding vision-language-action model in spatial foundation priors},
  author={Zhang, Zhengshen and Li, Hao and Dai, Yalun and Zhu, Zhengbang and Zhou, Lei and Liu, Chenchen and Wang, Dong and Tay, Francis EH and Chen, Sijin and Liu, Ziwei and others},
  journal={arXiv preprint arXiv:2510.17439},
  year={2025}
}

@article{3d-mix,
  title={3d-mix for vla: A plug-and-play module for integrating vggt-based 3d information into vision-language-action models},
  author={Yu, Bin and Lian, Shijie and Lin, Xiaopeng and Shen, Zhaolong and Wei, Yuliang and Liu, Haishan and Wu, Changti and Yuan, Hang and Wang, Bailing and Huang, Cong and others},
  journal={arXiv preprint arXiv:2603.24393},
  year={2026}
}

@article{robomonkey,
  title={Robomonkey: Scaling test-time sampling and verification for vision-language-action models},
  author={Kwok, Jacky and Agia, Christopher and Sinha, Rohan and Foutter, Matt and Li, Shulu and Stoica, Ion and Mirhoseini, Azalia and Pavone, Marco},
  journal={arXiv preprint arXiv:2506.17811},
  year={2025}
}

@article{CoVer-VLA,
  title={Scaling verification can be more effective than scaling policy learning for vision-language-action alignment},
  author={Kwok, Jacky and Zhang, Xilun and Xu, Mengdi and Liu, Yuejiang and Mirhoseini, Azalia and Finn, Chelsea and Pavone, Marco},
  journal={arXiv preprint arXiv:2602.12281},
  year={2026}
}

@article{verispace,
  title={VeriSpace: Spatially Grounded Action Verification for Vision-Language-Action Models},
  author={Zhao, Guiyu and Guo, Longteng and Zhu, Junyou and Fu, Jun and Mei, Yanghong and Cao, Bin and Jiang, Jie and He, Xingjian and Liu, Jing},
  journal={arXiv preprint arXiv:2606.10568},
  year={2026}
}

@article{VLA-Pilot,
  title={Towards deploying vla without fine-tuning: Plug-and-play inference-time vla policy steering via embodied evolutionary diffusion},
  author={Li, Zhuo and Liu, Junjia and Dong, Zhipeng and Teng, Tao and Rouxel, Quentin and Caldwell, Darwin and Chen, Fei},
  journal={IEEE Robotics and Automation Letters},
  volume={11},
  number={5},
  pages={6234--6241},
  year={2026},
  publisher={IEEE}
}

@article{PhysVLA,
  title={PhysVLA: Towards Physically-Grounded VLA for Embodied Robotic Manipulation},
  author={Chandra, Namai and Damodaran, Shriram and Wang, Lin},
  journal={arXiv preprint arXiv:2606.13886},
  year={2026}
}

@article{vlsa,
  title={VLSA: Vision-Language-Action Models with Plug-and-Play Safety Constraint Layer},
  author={Hu, Songqiao and Liu, Zeyi and Liu, Shuang and Cen, Jun and Meng, Zihan and He, Xiao},
  journal={arXiv preprint arXiv:2512.11891},
  year={2025}
}

@article{A2C2,
  title={Leave no observation behind: Real-time correction for vla action chunks},
  author={Sendai, Kohei and Alvarez, Maxime and Matsushima, Tatsuya and Matsuo, Yutaka and Iwasawa, Yusuke},
  journal={arXiv preprint arXiv:2509.23224},
  year={2025}
}

@article{object,
  title={Object-Centric Residual RL for Zero-Shot Sim-to-Real VLA Enhancement},
  author={Kim, Kinam and Saito, Namiko and Kim, Heecheol and Ikeuchi, Katsushi and Choo, Jaegul and Matsushita, Yasuyuki},
  journal={arXiv preprint arXiv:2606.18953},
  year={2026}
}

@inproceedings{clip,
  title={Learning transferable visual models from natural language supervision},
  author={Radford, Alec and Kim, Jong Wook and Hallacy, Chris and Ramesh, Aditya and Goh, Gabriel and Agarwal, Sandhini and Sastry, Girish and Askell, Amanda and Mishkin, Pamela and Clark, Jack and others},
  booktitle={International conference on machine learning},
  pages={8748--8763},
  year={2021},
  organization={PmLR}
}

@article{dinov2,
  title={Dinov2: Learning robust visual features without supervision},
  author={Oquab, Maxime and Darcet, Timoth{\'e}e and Moutakanni, Th{\'e}o and Vo, Huy and Szafraniec, Marc and Khalidov, Vasil and Fernandez, Pierre and Haziza, Daniel and Massa, Francisco and El-Nouby, Alaaeldin and others},
  journal={arXiv preprint arXiv:2304.07193},
  year={2023}
}

@inproceedings{dpt,
  title={Vision transformers for dense prediction},
  author={Ranftl, Ren{\'e} and Bochkovskiy, Alexey and Koltun, Vladlen},
  booktitle={Proceedings of the IEEE/CVF international conference on computer vision},
  pages={12179--12188},
  year={2021}
}

@article{groundedsam,
  title={Grounded sam: Assembling open-world models for diverse visual tasks},
  author={Ren, Tianhe and Liu, Shilong and Zeng, Ailing and Lin, Jing and Li, Kunchang and Cao, He and Chen, Jiayu and Huang, Xinyu and Chen, Yukang and Yan, Feng and others},
  journal={arXiv preprint arXiv:2401.14159},
  year={2024}
}

@inproceedings{depthanything,
  title={Depth anything: Unleashing the power of large-scale unlabeled data},
  author={Yang, Lihe and Kang, Bingyi and Huang, Zilong and Xu, Xiaogang and Feng, Jiashi and Zhao, Hengshuang},
  booktitle={Proceedings of the IEEE/CVF conference on computer vision and pattern recognition},
  pages={10371--10381},
  year={2024}
}

@article{fastwam,
  title={Fast-wam: Do world action models need test-time future imagination?},
  author={Yuan, Tianyuan and Dong, Zibin and Liu, Yicheng and Zhao, Hang},
  journal={arXiv preprint arXiv:2603.16666},
  year={2026}
}

@article{wmpo,
  title={Wmpo: World model-based policy optimization for vision-language-action models},
  author={Zhu, Fangqi and Yan, Zhengyang and Hong, Zicong and Shou, Quanxin and Ma, Xiao and Guo, Song},
  journal={arXiv preprint arXiv:2511.09515},
  year={2025}
}

@article{bridgevla,
  title={Bridgevla: Input-output alignment for efficient 3d manipulation learning with vision-language models},
  author={Li, Peiyan and Chen, Yixiang and Wu, Hongtao and Ma, Xiao and Wu, Xiangnan and Huang, Yan and Wang, Liang and Kong, Tao and Tan, Tieniu},
  journal={Advances in Neural Information Processing Systems},
  volume={38},
  pages={63635--63673},
  year={2026}
}

@article{openvlaoft,
  title={Fine-tuning vision-language-action models: Optimizing speed and success},
  author={Kim, Moo Jin and Finn, Chelsea and Liang, Percy},
  journal={arXiv preprint arXiv:2502.19645},
  year={2025}
}

@inproceedings{qformer,
  title={Blip-2: Bootstrapping language-image pre-training with frozen image encoders and large language models},
  author={Li, Junnan and Li, Dongxu and Savarese, Silvio and Hoi, Steven},
  booktitle={International conference on machine learning},
  pages={19730--19742},
  year={2023},
  organization={PmLR}
}

@article{sun2026atomvla,
  title={{AtomVLA}: Scalable Post-Training for Robotic Manipulation via Predictive Latent World Models},
  author={Sun, Xiaoquan and Xu, Zetian and Cao, Chen and Liu, Zonghe and Sun, Yihan and Pang, Jingrui and Zhang, Ruijian and Yang, Zhen and Pang, Kang and He, Dingxin and others},
  journal={arXiv preprint arXiv:2603.08519},
  year={2026}
}

@article{zhu2026can,
  title={Can Vision-Language-Action Models Learn from Real-World Data Continually without Forgetting?},
  author={Zhu, Jiarun and Hong, Yijun and Sun, Xiaoquan and Xu, Zetian and He, Qijun and Chen, Haijier and Wang, Zhiyong and Yuan, Mingqi and Zeng, Wenjun and Chen, Jiayu},
  journal={arXiv preprint arXiv:2605.26820},
  year={2026}
}

@article{song2026rethinking,
  title={Rethinking the Practicality of Vision-Language-Action Models: A Comprehensive Benchmark and an Improved Baseline},
  author={Song, Wenxuan and Chen, Jiayi and Sun, Xiaoquan and Lei, Huashuo and Qin, Yikai and Zhao, Wei and Ding, Pengxiang and Zhao, Han and Wang, Tongxin and Hou, Pengxu and others},
  journal={arXiv preprint arXiv:2602.22663},
  year={2026}
}

@article{sun2606himem,
  title={{HiMem-WAM}: Hierarchical Memory-Gated World Action Models for Robotic Manipulation},
  author={Sun, Xiaoquan and Zhang, Ruijian and Cao, Chen and Sun, Yihan and Chen, Jiahui and Xu, Zetian and Chen, Bo and Chen, Haijier and Yang, Zhen and Zhu, Jiarun and others},
  journal={arXiv preprint arXiv:2606.10363},
  year={2026}
}


\end{document}